\pdfoutput=1
\documentclass[nouppercase]{kaia}
\usepackage{amsmath}
\usepackage{algorithm}
\usepackage{amsfonts}
\usepackage{algorithmic}
\usepackage{graphicx}
\usepackage{booktabs}
\usepackage{multirow}

\usepackage{amssymb}
\usepackage{pifont} % For \ding{51} and \ding{55}
\usepackage{subcaption}
\usepackage{caption}
\usepackage{array}
\usepackage{longtable}
\usepackage{eso-pic} % for the "Accepted at KAIA 2024" note on page 1

\title{Clustering based Pseudo Labeling Strategy \\ for Class Incremental Unsupervised Domain Adaptation} % 임시 title. 더 나은 제목 생각나면 공유해주세요. --> 넵

\author{Chorong Park}{a}
\author{Hyunsoo Song$^{\ast}$}{b}
\affiliation{Korea University/Department of Applied Artificial Intelligence, Seoul-si, Republic of Korea, crpark@korea.ac.kr}{a}
\affiliation{KyungHee University/Department of Computer Science and Engineering, Yongin-si, Republic of Korea, songhs@khu.ac.kr}{b}
\email{$^{\ast}$Corresponding author: songhs@khu.ac.kr}

\begin{document}

\AddToShipoutPictureFG*{\AtPageUpperLeft{\raisebox{-1.2cm}{\hspace*{\oddsidemargin}\hspace*{1in}{\small Accepted at KAIA 2024 Summer}}}}
\maketitle
\begin{abstract}
Class-Incremental Unsupervised Domain Adaptation (CI-UDA) is a research area interested in adapting a model to an unlabeled target domain by leveraging labeled source domain data. Once target domain data is processed by the model, it becomes inaccessible, leading to catastrophic forgetting of previously learned classes. To address this, existing research employs prototypes to store target samples for continuous access. However, while prototypes mitigate this issue, they can also retain ineffective knowledge, hindering the learning of new classes, a problem known as `negative transfer.' Therefore, researchers in CI-UDA must balance retaining useful knowledge and improving training accuracy. We propose a novel pseudo-labeling approach called clustering-based pseudo-labeling (CPL) within the CI-UDA framework. Based on this approach, we implement a method named CPL-GMM which uses Gaussian Mixture Model (GMM) clustering. Our method is evaluated using the Office-Home-CI dataset across various transition scenarios, demonstrating its efficacy in improving overall training mean accuracy.
 
 % abstract는 conclusion 작성 후 작성 
\end{abstract}
\section{Introduction}

% 전체적으로
% 1) 분야 자체의 개괄
% 2) 필요성
% 3) 문제 정의
% 4) 기존 방법과 그 한계
% 5) 우리의 접근법 (메소드 상세히 설명하는 것이 아니라 수도레이블링 개선의 필요성 또는 가치 설명하고 우리의 목표)
% 위의 플로우로 구성해주세요
% 챗본은 문법 검사 등 제한적인 용도로만 사용 권장하고, 챗봇 사용한 경우 반드시 한글자 한글자 직접 검수해서 의도와 다른 표현이 있는지 체크하기 -->넵

\begin{figure}[htb!] 
\centerline{\includegraphics[width=0.9\linewidth]{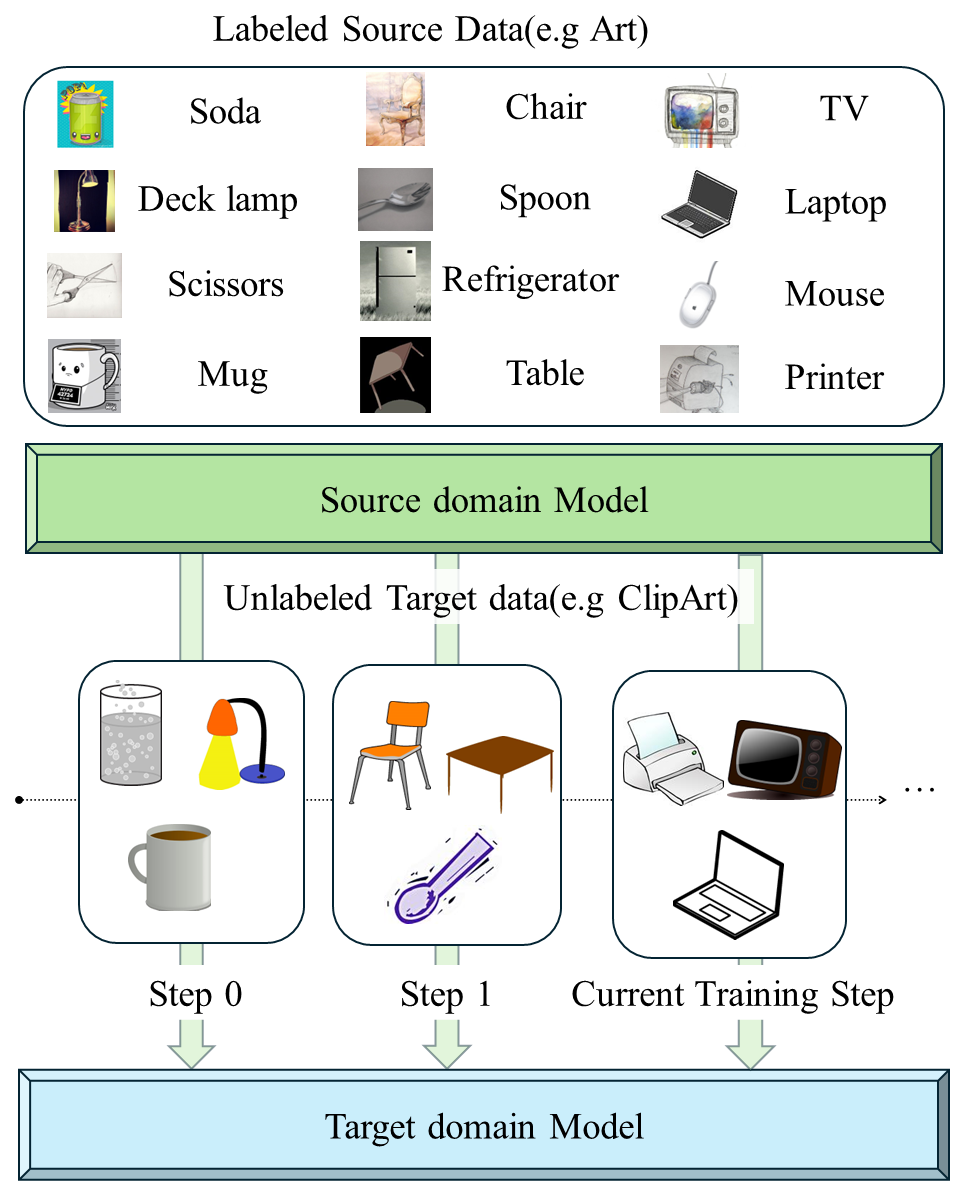}}
\caption{Real-Time Training and Knowledge Transfer in CI-UDA}
\label{fig:intro}
\end{figure}

Class-Incremental Unsupervised Domain Adaptation (CI-UDA) is a machine learning field which is designed for practical scenarios where unlabelled target data comes incrementally by class, necessitating continuous model learning. This field typically assumes a limited memory size, which restrict revisiting previously learned target data.
% figure 

As shown in Figure \ref{fig:intro}, the source domain model, with labeled information, performs real-time inference at each training step as new target domain data is incrementally introduced. The inference results from the source model, obtained through real-time processing of target domain data, are utilized for knowledge transfer to the target domain. Given that target domain data is not accessible once it has been processed, a portion of this data is retained in memory during the current training step to reuse later.
% figure ends

A significant issue in CI-UDA is the phenomenon known as catastrophic forgetting, where the model forgets initial target data after learning new classes incrementally, leading to a severe decline in accuracy. Various studies have proposed solutions to address this issue. For instance, methods such as Some researches\cite{Proca}\cite{icarl} mitigate catastrophic forgetting by reusing saved few data points(prototypes) which are selected through source domain knowledge via pseudo-labeling. 

However, this approach introduces another problem related to learning new classes. Recent studies\cite{ba3us}\cite{icarl}\cite{CI-DA}\cite{PLDCA} identify this problem as negative transfer, which means that training the selected prototypes affect negative influence also to the model. i.e., prototypes fail to represent each class correctly as their source knowledge is biased. 

In prototype based CI-UDA\cite{Proca}\cite{PLDCA}, the pseudo-label is a key to learn the target model from unlabeled target data. Consequently, our goal is to obtain more accurate pseudo-label. Existing approaches\cite{icarl}\cite{Proca}\cite{PLDCA} assign pseudo-label using distance between each feature point and class mean centers of unlabeled target domain samples which are described by the source model. Especially in the context of these researches, we find room for improvement in pseudo-labeling methods.
%Existing pseudo-labeling techniques use class mean centers derived from features to assign labels to unlabeled target domain samples. This involves calculating the distance between the feature mean center, extracted by the source model, and each class mean feature center, labeling the sample based on the closest class mean feature center. 

% source domain knowledge 를 사용하는 것에 '더해서' 우리는 피쳐의 분포를 활용해 레이블링의 정확도를 향상시킬 수 있음을 주장한다
We claim that distribution of feature points, not only source domain knowledge, can be utilized to pseudo-labeling. Through this insight, we propose clustering based pseudo-labeling (CPL) approach. 
Based on this approach, We also implement a novel method `CPL-GMM' in this paper.

%we opted for an advanced clustering technique by employing Gaussian Mixture Models (GMM), which are robust to outliers. Using features extracted by the source model, we performed clustering to separate target images. The separated images were then matched to actual classes by computing the distance between each cluster center and the standard class mean feature, thus enabling the labeling of unlabeled target samples through GMM clustering.
%---figure
As illustrated in Figure \ref{fig:intro}, the source domain model, with labeled information, performs real-time inference at each training step as new target domain data is incrementally introduced. The inference results from the source model, obtained through real-time processing of target domain data, are utilized for knowledge transfer to the target domain. Given that target domain data is not accessible once it has been processed, a portion of this data is retained in memory during the current training step to reuse later.
%---figure-end
Our purpose with this improved pseudo-labeling process is to make inferences that are closer to the real class label, thereby further alleviating the issues of both `catastrophic forgetting' and `negative transfer.' These improvements contribute to a more advantageous training environment, resulting in increased average accuracy across the entire range of the target model. At the end, we evaluate of novel model on diverse domain adaptation from Office Home dataset\cite{officehome}.

%This was confirmed in the experiment with Office Home dataset\cite{officehome}, which is frequently employed in domain adaptation research.

% ProCA / PLDCA 소개 + 그 한계점 (수도레이블링 방법에 있어서의 한계점과 한계점에 따른 문제점)-->완료

% CIUDA에서 수도레이블링의 중요성 설명 -->완료

% 아주 간략하게 우리의 목표 (수도레이블링을 더 정확히 하기 위한 알고리즘 제안) 설명.-->완료

%-->통합 완료 
\section{related work}

Where only few labeled target data are given, Class-Incremental Domain Adaptation (CI-DA) aims to preserve accuracy despite the number of training classes increases by maintaining the knowledge acquired from the source model and previously learned classes. Prototypes are introduced as exemplar sets to facilitate the retention and recall of this knowledge\cite{CI-DA}. This approach defines a training environment for learning target domain classes, inspired by Prototypical Networks\cite{snell2017prototypical}, which represents each class with mean of its examples as prototype for few-shot learning. Given the challenges of training in non-labeled environments, they employ one-shot learning with target samples. This method aims to classify both target-source shared classes and assign unique semantic labels to target-private samples. %

% CI-UDA %
Some researches expand their field to more challenging task which is called as Class-Incremental Unsupervised Domain Adaptation (CI-UDA). They assume that no any labeled target data is given. 
Some researches such as iCaRL\cite{icarl} effectively integrates prototypes within CI-UDA, facilitating the retention of prior knowledge during the learning of new classes. This approach shows significant improvements, even among the initial trials. %
certain training approach\cite{Proca}\cite{PLDCA} uses prototypes to mitigate catastrophic forgetting by training prototypes which are composed by pseudo-labeling from unlabeled target data. In CI-UDA, memory size is assumed to limited. Therefore, upon encountering new target training data, the model selects samples to become prototypes and saves them into an exemplar set with pseudo-labels. ProCA\cite{Proca} processes target samples with the source domain model. Samples exceeding a certain confidence threshold are selected to construct prototypes, which are then memorized with pseudo-labels using feature mean centroids. Similarly, PLDCA\cite{PLDCA} constructs prototypes using the similar methods as in ProCA. Target samples that do not exceed the fixed threshold are augmented and used to compute the target contrastive loss. Because loss functions and prototypes are organized based on pseudo-label, thus pseudo-labeling accuracy is crucial to the target model’s performance. %

% 수도 레이블링 참고할만한 페이퍼들 %
We refer some previous studies which explore pseudo-labeling algorithms in similar tasks. One notable study\cite{pseudo-labelcurriculm} proposes a pseudo-labeling curriculum applying a density-based clustering algorithm. This study adopt a strategy that learns from high density samples to low density samples progressively. Another significant research\cite{rhee2019efficient} introduces adaptive threshold adjustment for pseudo-labeling, rather than relying on a fixed confidence threshold. This approach assigns high weights to high-confidence pseudo-labels and low weights to low-confidence ones. In the field of semantic segmentation, A study\cite{Gong_2023_CVPR} addresses the correction of low-quality pseudo-labels. This paper introduces a novel continuous recognition mixed model using implicit neural representation, replacing heuristic components of pseudo-labeling with a stochastic mixed model, enabling pixel-wise modification for semantic segmentation. A research\cite{kim2024vlm} utilizes a frozen pre-trained model to identify and return the location and class of detected objects within an input image. Subsequently, the Vision-Language Model (VLM) evaluates the bounded box class predictions by providing a yes/no response regarding their accuracy. These responses are used to refine the pseudo-ground truth (pseudo-GT), retaining the validated potential objects for training. 

These studies collectively highlight the significance of pseudo-labeling and prototype-based methods in advancing the field of unsupervised domain adaptation, particularly in class-incremental scenarios.

\section{Prototype-Guided Continual Adaptation}

\begin{figure} [h]
\begin{center}
\includegraphics[width=1.0\linewidth]{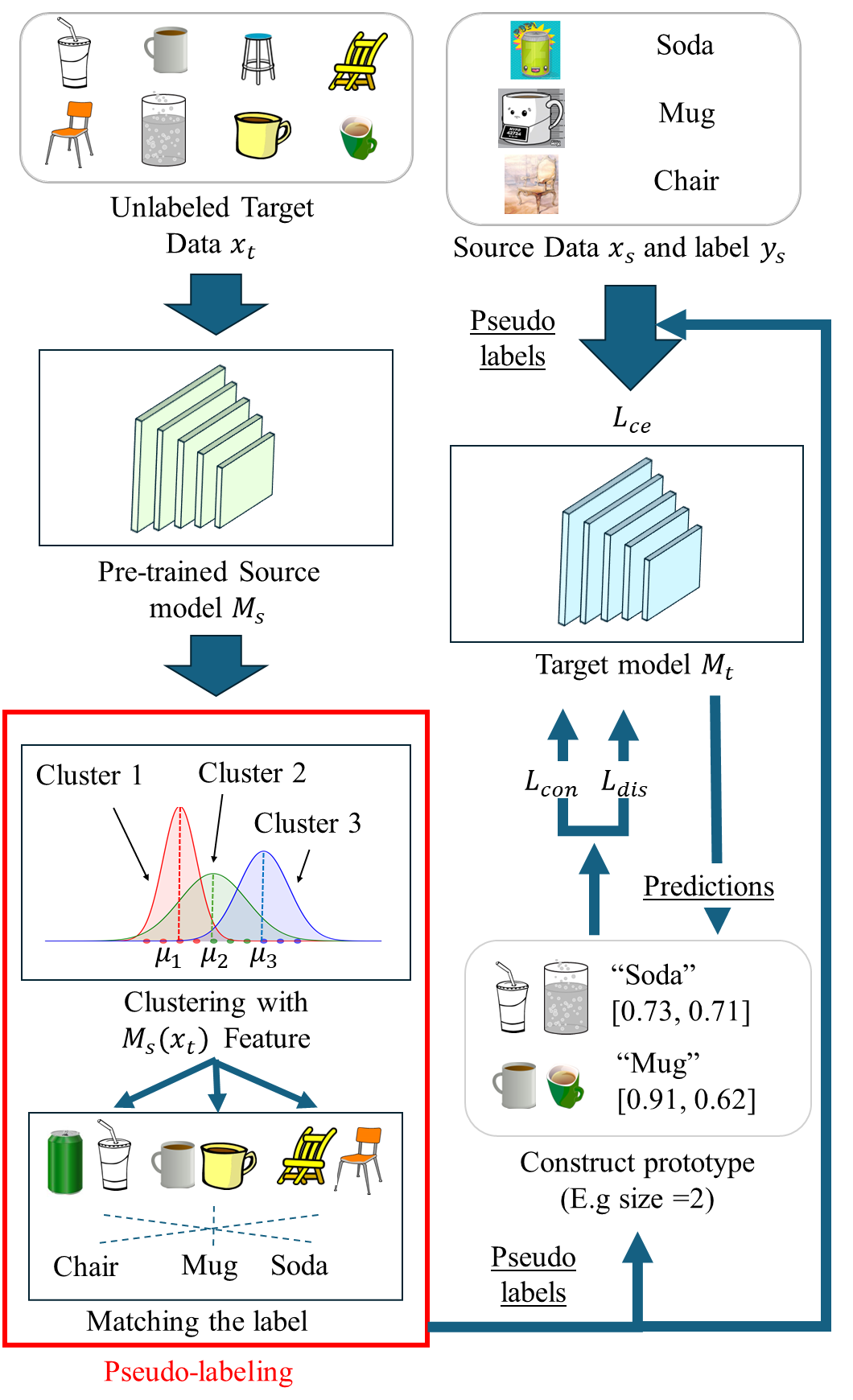}
\end{center}
\caption{Process for Mapping Gaussian cluster labels to feature means divided by classes}
\label{fig:short}
\end{figure}

In this section, we show the overall framework\cite{Proca} what we follow, as illustrated as Figure \ref{fig:short}. This framework is conducted for Class Incremental Unsupervised Domain Adaptation (CI-UDA).

\subsection{prototype construct and update}
$$
{P}=\left\{\left(\mathbf{p}_i, \bar{y}_i, \mathbf{h}_i\right)\right\}_{i=1}^N
$$ 
The prototype comprises three components: (1) the sample selected from the target data, (2) the generated pseudo-label, and (3) the soft prediction result of the sample. In the conventional method, the prediction result of the source model is utilized; however, we have opted to use the prediction result of the Gaussian Mixture Model(GMM) cluster instead. Here, $N$ denotes the number of prototypes.\\
$G_t$ denotes the feature extractor in target model. $C_k$ means the cluster center of matched class k, the $m$-th prototype for collecting M prototypes for class k can be obtained as follows. 
\begin{equation} 
\mathbf{p}_m^k=\underset{\mathbf{x}^k \in {D}_t^k}{\arg \min }\left\|{\mathbf{C}_{k}} - \frac{1}{m}\left[G_t\left(\mathbf{x}^k\right)+\sum_{i=1}^{m-1} G_t\left(\mathbf{x}_i^k\right)\right]\right\|_2
\label{eq:construct_prototype}
\end{equation}
Let $x$ in the target domain $D_t$ be  a target sample that has been identified as belonging to a confident class through the inference of the source model, exceeding a certain threshold. new sample of $x$ in the prototype is determined based on a distance-based calculation using the Euclidean distance between the feature average of $x$ and the feature average of samples recruited as class k defined by the Gaussian Mixture Model (GMM). The closest samples are selected first as prototypes.

\subsection{losses}
\begin{equation}
\mathcal{L}_{total} = \min_{\left\{\theta \right\}} \left[  \mathcal{L}_{c e}\left(\theta \right)+\lambda \mathcal{L}_{\text {con }}\left(\theta \right)+\eta \mathcal{L}_{\text {dis }}\left(\theta \right)\right]
\label{eq:total_loss}
\end{equation}

we propose a novel pseudo labeling approach on existing learning framework\cite{Proca}, this learning framework integrates three distinct loss functions. These loss functions are: (1) cross-entropy (CE) loss, which aligns the source data labels with pseudo-label information; (2) contrastive loss, which minimizes intra-class distances while maximizing inter-class distances in the subspace; and (3) knowledge distillation loss, which ensures that the pseudo-label inference of prototypes remains consistent across model updates. We will now provide a detailed explanation of each of these loss functions. ($\theta$ is parameter to optimize and $\lambda$,$\eta$ are loss coefficients.)

Speaking of cross-entropy loss, $\mathcal{L}_{ce}$, a total of two losses are calculated. One is the source labeled database, which allows the model to infer the source label through the source sample. This is to utilize the information in the source database with the label. The second is target sample and pseudo-label. Since this pseudo-label is not obtained through the model, the model receives target samples and be guided to predict them as pseudo-labels. Since both are obtained through cross-entropy loss, it is called ce loss. The calculation method of ce loss is as follows. The model parameters are updated in a way that the actual y value (pseudo-label in the case of target domain) is the same as the $\bar{y_t} $ value expected by the model, the smaller the loss. This loss function ensures that the model learns to predict labels accurately for both the source and target domains. (N in \eqref{eq:cross_entropy} is number of data sample, which can be source data and prototype data in each case, y is real label or pseudo-label and $\hat{y}$ is model prediction label)
    
\begin{equation}
\mathcal{L}_{c e}\left(\theta \right)=-\sum_{i=1}^N y_i \log \left(\hat{y}_i\right)
\label{eq:cross_entropy}
\end{equation}        

The contrastive loss works to minimize the intra-class distance and maximize the inter-class distance with pseudo-labels. This loss function ensures that data points belonging to the same class are close together, while those from different classes are well-separated in the embedding space. The contrastive loss is defined as follows:
\begin{equation}
\mathcal{L}_{\text {con }}=-\log \frac{\exp \left(\mathbf{v}_i^{\top} \mathbf{f}_s^{\mathbf{y}_i} / \tau\right)}{\exp \left(\mathbf{v}_i^{\top} \mathbf{f}_s^{\bar{y}_i} / \tau\right)+\sum_{j=1, j \neq \bar{y}_i}^{K-1} \exp \left(\mathbf{v}_i^{\top} \mathbf{f}_s^j / \tau\right)}
\label{eq:loss_con}
\end{equation}
Here, $v_i$ denotes extracted feature of $i$-th prototype, $\mathbf{f}_s^{\mathbf{y}_i}$ means feature center of source domain which is calculated with the same prototype class $\mathbf{y}_i$. $v_i^{\top}$ is transposed for dot product between $v_i$ and $\mathbf{f}_s^{\mathbf{y}_i}$, K is number of all source class, and $\tau$  is a hyperparameter that adjusts the model's sensitivity when comparing similarities and differences. If the features of the source domain belong to the same class as the pseudo-label and their cosine similarity is high, they serve as the numerator. Conversely, features from different classes are placed in the denominator, forming a loss in the shape of negative log likelihood.

\begin{equation}
\mathcal{L}_{\text {dis }}=-\frac{1}{N} \sum_{i=1}^N \mathbf{h}_i^{\top} \log C\left(G\left(\mathbf{p}_i\right)\right)
\label{eq:loss_dis}
\end{equation}
The knowledge distillation loss aims to ensure that the predictions for target samples stored in the prototype remain consistent between training iterations. After each training step, the results from the existing target model should not differ significantly from those of the newly trained model when processing the same target samples. This method addresses the catastrophic forgetting phenomenon, which occurs during incremental training when learning new classes leads to a decrease in the performance on previously learned classes.

When Classifier $C$ classifies features extracted by Extractor $G$ by inferring the $i$-th prototype($\mathbf{p}_i$) with the target model($N$ in \eqref{eq:loss_dis} denotes number of prototypes), that result is compared to soft labels $h_i$ from GMM cluster with cross-entropy operation. The objective of the knowledge distillation loss is to preserve the previously acquired knowledge and maintain the performance on earlier classes.

 %%% 

\section{Clustering based Pseudo-Labeling}
\begin{algorithm}
%Proca 논문에서 가져온 pseudo-code인데 아직 유사점이 많아서 걸림. 
\caption{Training process of CPL-GMM}
\label{alg:proca}
\begin{algorithmic}[1]
\REQUIRE Unlabeled target data ${D}_t = \{x_i\}_{i=1}^{n_t}$ at the current time; Pre-trained source model $\{G, C\}$; Prototype memory bank ${P}$; Training epoch $E$;
\STATE Cluster shared classes based on \ref{eq:GMM} ;
\STATE Assign target pseudo labels based on \ref{eq:cluster_center};
\FOR{$e = 1$ to $E$}
    \STATE Update prototypes as \ref{eq:construct_prototype};
    \STATE Extract target features as $G(x)$ based on $G$;
    \STATE Obtain target predictions $C(G(x))$ based on $C$;
    \STATE Compute $\mathcal{L}_{con}, \mathcal{L}_{dis}$ based on Eqns. \ref{eq:loss_con} and \ref{eq:loss_dis};
    \STATE Update $G$ and $C$ by optimizing \ref{eq:total_loss};
\ENDFOR
\STATE \textbf{return} $G$ and $C$
\end{algorithmic}
\end{algorithm}

%\subsection{Pseudo-labeling with Gaussian Mixture Model Clustering}
\subsection{Gaussian Mixture Model(GMM)}
 Gaussian Mixture Model (GMM) is a probabilistic model that assumes data is generated from multiple Gaussian distributions. Each data point $x_i$ is generated according to the $k$-th cluster with a probability $w_k$ from the Gaussian distribution $N(\mu_k, \sigma_k)$. The formula for GMM is expressed as:
 
\begin{equation}
p\left(x_i\right)=\sum_{k=1}^K w_k \cdot N\left(x_i \mid \mu_k, \Sigma_k\right),
\label{eq:GMM}
\end{equation}

where $K$ denotes number of Clusters and $p(x_i)$ is defined as the weighted sum of the probability density values of $x_i$ in each Gaussian distribution, with $w_k$ representing the weights for each distribution. In Gaussian mixture models (GMMs), the mean $\mu_k$ and variance $\sigma_k$ of each Gaussian component are typically optimized during the M-step of the Expectation-Maximization (EM) algorithm in this algoritm. These means can be initialized using specific values during the clustering process.

In Gaussian Mixture Models (GMMs), the means $\mu_k$ and variances $\sigma_k$ of each Gaussian component are typically optimized during the M-step of the Expectation-Maximization (EM) algorithm. However, these means can be initialized with specific values during the clustering process.
In our method, we initialized the GMM cluster means using class feature centroids. These centroids were calculated from the feature averages within each class before full refinement. It can be expected to fitted close to correct class label by this initialization strategy. In addition, proper initialization of $\mu_k$ in GMMs can significantly reduce the convergence time and the number of iterations required, enhancing clustering efficiency and effectiveness. We expect that using class centroids as initial cluster means will assist in accurately placing the clusters.

% 추가 끝
\subsection{Pseudo-Labeling Using Clustering Results}
\begin{figure}
    \centering
    \includegraphics[width=1.0\linewidth]{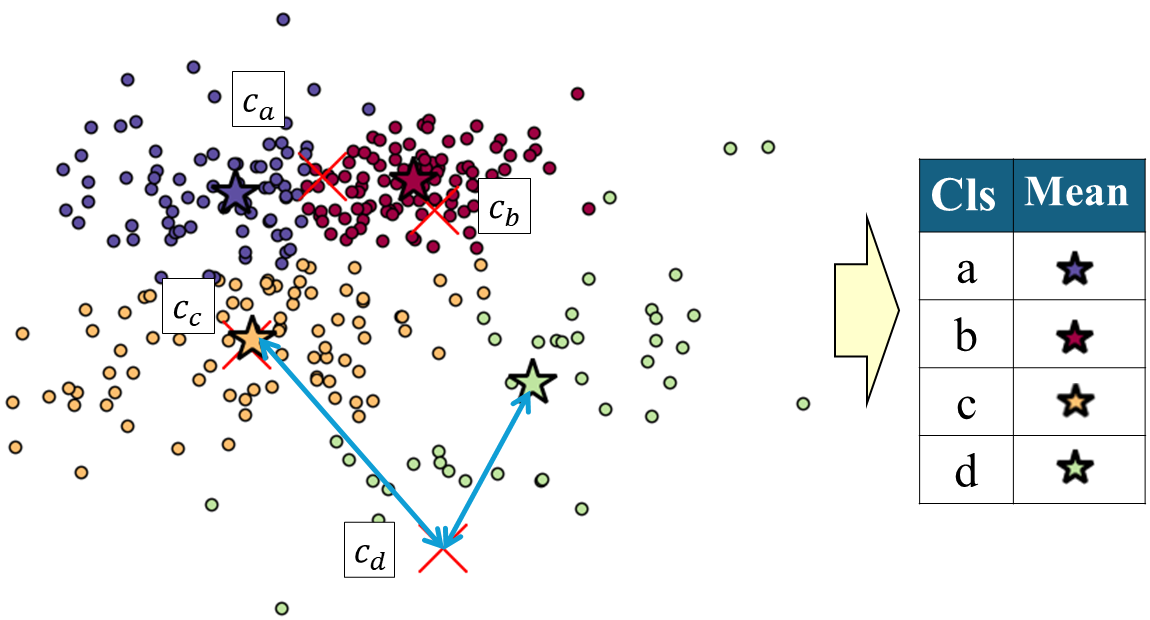}
    \caption{Visual representation of assigning pseudo-label to Gaussian cluster: Each star represents cluster mean(\textbf{mean}). X mark represents class centroid(\textbf{cls}).}
    \label{fig:enter-label}
\end{figure}

We assume that distribution of feature points in each class can be approximated by a single Gaussian. In this assumption, we assign pseudo-label of a class to the point in each cluster. For that, each cluster have to find a correspondent class. First, cluster mean is defined as Equation \ref{eq:cluster_center}. Then we simply matched the clusters to their closest classes. This is done by calculating the distance between the mean of each cluster and the class centroids by algorithm as Equation \ref{eq:cluster_matching}. As a result, the points in each cluster are assigned to the class label, which has nearest centroid, as shown as Figure \ref{fig:enter-label}.
\begin{itemize}

    \item \textbf{Cluster mean calculation:} Compute the mean \( \mathbf{c}_k \) of each cluster \( k \). ($l_i$ is i-th cluster own label and $N_k$ is number of data samples in each cluster).
    \begin{equation}
        \label{eq:cluster_center}
        \mathbf{c}_k = \frac{1}{N_k} \sum_{i=1}^{N_k} \mathbf{x}_i \quad \text{where} \quad l_i = k
        \end{equation}
    
    \item \textbf{Class matching:} Match each cluster \( k \) to the nearest target class mean feature centroid. \( \mathbf{m}_j \).(e.g \ref{fig:enter-label})
    \begin{equation}
        \text{Class}(k) = \arg \min_j \ \|\mathbf{c}_k - \mathbf{m}_j\|
        \label{eq:cluster_matching}
    \end{equation}
\end{itemize}

% shared class detection 과 initial centroid 구하는 과정, training 과정 등도 proca citation 하면서 (그러나 related work 할 때 처럼 남의 메소드 소개하는 느낌이 아니라 우리의 novel 하지 않은 메소드로서) 소개하기
% proca의 prototype 선정과 loss 함수 전부 소개하기 (citation 달고)
% 이 논문만 봐도 전과정을 알 수는 있게 하기 (그림 하나로 전 과정을 표현할 수 있는 피겨도 작성해주세요)
% Method 섹션을 두개로 분리했습니다. 본 섹션에서는 GPL 제외 전체 메소드를 설명해주세요. (혹시 헷갈릴까봐 정리: Intro에서는 proca 등 기존연구의 우리 연구 맥락에서의 의의, Related work에서는 proca등 기존연구의 대략적인 모든 것, 이 섹션에서는 ProCA나 PLDCA 그 자체가 아니라 '우리가' 사용한 GPL 이외의 나머지 메소드 수식과 구조 포함 자세히. Proca와 동일하더라도 적기)

\section{Experimental Results}

% 지금까지 모아왔던 실험 결과 작성 %
% 모든 figure 와 table에 들어가는 텍스트의 크기는 실제 논문상에서 본문 텍스트 크기와 가능한 일치하도록 조정하기.
% 실험 결과는 읽는 사람이 봤을 때 궁금할만한 순서대로. 예를 들면 total accuracy table이 가장 먼저오고 tsne 비주얼라이제이션은 나중에 오도록.
%카톡으로 이야기 했던 대로, 실험 figure 혹은 table 에 대해 세세하게 항목별로 설명 반드시 작성하기. 독자는 figure와 table을 보면서 본문을 참고하는게 아니라, 본문을 읽어가며 figure와 table을 참고할 것이라고 가정하세요.
% Two column 이므로, 하나하나의 table, figure 크기가 제한되는데, 한번에 많은 정보를 담아야 할 경우 'table*' 또는 'figure*' 사용해서 양쪽 column에 걸쳐 크게 작성이 가능함. 다만 너무 많이 사용하면 좋지 않을 듯.
\begin{table*}[t]
\centering
\resizebox{\textwidth}{!}{%
\setlength{\tabcolsep}{1.5pt}
\begin{tabular}{lccccccccccccccc}
\hline
Method & DA & CI & Ar→Cl & Ar→Pr & Ar→Rw & Cl→Ar & Cl→Pr & Cl→Rw & Pr→Ar & Pr→Cl & Pr→Rw & Rw→Ar & Rw→Cl & Rw→Pr  \\ \hline
ResNet-50 & \ding{55} & \ding{55} & 47.6 & 65.2 & 72.7 & 54.7 & 62.8 & 66.1 & 52.4 & 44.7 & 74.0 & 66.2 & 47.4 & 77.4  \\
BA$^3$US \cite{ba3us} & \ding{51} & \ding{55} & 33.7 & 39.7 & 63.2 & 36.6 & 39.1 & 53.7 & 36.5 & 24.9 & 53.4 & 52.2 & 35.9 & 65.9\\
CIDA \cite{CI-DA} & \ding{51} & \ding{51} & 32.2 & 45.9 & 49.1 & 36.5 & 48.6 & 46.6 & 51.6 & 33.5 & 59.0 & 64.0 & 38.0 & 65.1\\
ProCA \cite{Proca} & \ding{51} & \ding{51} & 51.9 & 75.2 & \textbf{86.1} & \textbf{60.8} & 69.7 & 74.7 & 60.1 & \textbf{51.0} & \textbf{84.2} & \textbf{75.8} & 51.2 & 86.4 \\ \hline

Ours(before) & \ding{51} & \ding{51}& 54.4\scriptsize{$\pm$1.3} & \textbf{79.3\scriptsize{$\pm$0.1}} & 84.1\scriptsize{$\pm$0.8} &55.1\scriptsize{$\pm$0.7} & \textbf{73.7\scriptsize{$\pm$1.4}} & 74.0\scriptsize{$\pm$0.2}& 59.0\scriptsize{$\pm$1.6} & 47.4\scriptsize{$\pm$0.2} & 82.1\scriptsize{$\pm$0.1}& 70.8\scriptsize{$\pm$0.5}& 54.7\scriptsize{$\pm$0.5} & \textbf{86.8\scriptsize{$\pm$0.9}} \\

Ours(after) & \ding{51} & \ding{51}& \textbf{54.7\scriptsize{$\pm$0.1}} & 75.9\scriptsize{$\pm$0.6} & 85.0\scriptsize{$\pm$0.7} &58.0\scriptsize{$\pm$2.6} & 70.5\scriptsize{$\pm$0.5} & \textbf{75.0\scriptsize{$\pm$0.2}}& \textbf{60.3\scriptsize{$\pm$0.0}} & 48.3\scriptsize{$\pm$1.3.2} & 83.3\scriptsize{$\pm$0.8}& 71.5\scriptsize{$\pm$0.4}& \textbf{55.2\scriptsize{$\pm$0.5}} & 86.5\scriptsize{$\pm$1.5} \\
\hline
\end{tabular}%
}
\caption{Final Accuracy(\%) comparison on Office-Home-CI:}
\label{table:office_home}
\end{table*}
% \begin{table*}[t]
% \centering
% \resizebox{\textwidth}{!}{%
% \setlength{\tabcolsep}{1.5pt}
% \begin{tabular}{lccccccccccccccc}
% \hline
% Method & DA & CI & Ar→Cl & Ar→Pr & Ar→Rw & Cl→Ar & Cl→Pr & Cl→Rw & Pr→Ar & Pr→Cl & Pr→Rw & Rw→Ar & Rw→Cl & Rw→Pr  \\ \hline
% ResNet-50 & \ding{55} & \ding{55} & 47.6 & 65.2 & 72.7 & 54.7 & 62.8 & 66.1 & 52.4 & 44.7 & 74.0 & 66.2 & 47.4 & 77.4  \\
% BA$^3$US \cite{ba3us} & \ding{51} & \ding{55} & 33.7 & 39.7 & 63.2 & 36.6 & 39.1 & 53.7 & 36.5 & 24.9 & 53.4 & 52.2 & 35.9 & 65.9\\
% CIDA \cite{CI-DA} & \ding{51} & \ding{51} & 32.2 & 45.9 & 49.1 & 36.5 & 48.6 & 46.6 & 51.6 & 33.5 & 59.0 & 64.0 & 38.0 & 65.1\\
% ProCA \cite{Proca} & \ding{51} & \ding{51} & 51.9 & 75.2 & \textbf{86.1} & \textbf{60.8} & 69.7 & \textbf{74.7} & \textbf{60.1} & \textbf{51.0} & \textbf{84.2} & \textbf{75.8} & 51.2 & 86.4 \\ \hline
% Ours(CPL) & \ding{51} & \ding{51}& \textbf{54.4\scriptsize{$\pm$1.3}} & \textbf{79.3\scriptsize{$\pm$0.1}} & 84.1\scriptsize{$\pm$0.8} &55.1\scriptsize{$\pm$0.7} & \textbf{73.7\scriptsize{$\pm$1.4}} & 74.0\scriptsize{$\pm$0.2}& 59.0\scriptsize{$\pm$1.6} & 47.4\scriptsize{$\pm$0.2} & 82.1\scriptsize{$\pm$0.1}& 70.8\scriptsize{$\pm$0.5}& \textbf{54.7\scriptsize{$\pm$0.5}} & \textbf{86.8\scriptsize{$\pm$0.9}} \\
% \hline
% \end{tabular}%
% }
% \caption{Final Accuracy(\%) comparison on Office-Home-CI:}
% \label{table:office_home}
% \end{table*}
%experiment table end 

First, we show final accuracy of our proposed method CPL-GMM compared with previous work as shown as Table \ref{table:office_home}. We compare baseline(ResNet-50), BA$^3$US\cite{ba3us}, CIDA\cite{CI-DA}, and ProCA\cite{Proca} with ours(CPL-GMM). The baseline is ResNet-50, which is used as a backbone network in rest of all methods. In this table, we also provide information that each model considers domain adaptation and class-incremental learning or not. In this experiment, adaptation scenarios between four domains: Art (Ar), ClipArt (Cl), Product (Pr), and Real-World (Rw) which comprises 65 classes. The average number of images per class in each domain is 37, 67, 68, and 67, respectively. 

As a result, BA$^3$US and CIDA achieve even less accuracy than ResNet-50, which is their backbone network. For example, accuracy of BA$^3$US and CIDA are 33.7\% and 32.2\% respectively on adaptation Ar→Cl, but ResNet-50 achieves 47.6\%. We infer the reason is that there is no labeled target data points what their methods rely on. On the other hand, our method CPL-GMM achieves mean accuracy 54.4\%, 79.3\%, 73.7\%, 54.7\%, and 86.8\% which outperform to others on adaptation Ar→Cl, Ar→Pr, Cl→Pr, Rw→Cl, and Rw→Pr respectively. Notably, in the Ar→Pr and Cl→Pr condition, our method outperforms ProCA more than 4.0\%. Meanwhile, ProCA achieves better accuracy on Ar→Rw, Cl→Ar, Cl→Rw, Pr→Ar, Pr→Cl, Pr→Rw, and Rw→Ar. We speculate that our method flexibly estimate distribution of target classes. However it is limited to hold information of source domain stably, as much as ProCA.

%Training is conducted with the Office-Home dataset, which comprises 65 classes and there are four domains: Art (Ar), ClipArt (Cl), Product (Pr), and Real-World (Rw). The average number of images per class in each domain is 37, 67, 68, and 67, respectively. The experiments were based on the performance baseline achieved by the ProCA\cite{Proca} method, as the benchmark for this study. ResNet-50 was used as the backbone for our method, CPL-GMM. Additionally, BA$^3$US\cite{ba3us} and CIDA\cite{CI-DA} were included in the comparisons due to their notable performance in UDA and CI-UDA (\ref{table:office_home}).

%Our method, CPL-GMM, introduces a novel approach to CI-UDA, demonstrating significant potential for improvement. It is noteworthy that, across 12 domains, our experiments outperformed ProCA\cite{Proca} in 5 domains, while ProCA excelled in 7. but Notably, in the Ar→Pr condition, our method lagged by 4.1%. 

%Although the exact cause for this disparity remains unexplored, we believe that pseudo-labeling with clustering offers advantages that traditional methods lack, and there are ways to refine this approach for better utilization. In fact, as shown in \ref{table:office_home}, our method seems to achieve higher matching rates in the Ar→Cl domain due to the clustering-based pseudo-labeling. When examining pseudo-labeling accuracy across different training scopes, our results surpassed those of ProCA in more than half of the cases.

\begin{table}[t]
\centering
\resizebox{\columnwidth}{!}{%
\setlength{\tabcolsep}{3pt}
\begin{tabular}{|c|c|c|c|c|c|c|c|c|}
\hline
\multirow{3}{*}{Step (cls)} & \multicolumn{4}{c|}{Seq} & \multicolumn{4}{c|}{Rev} \\
\cline{2-9}
& \multicolumn{2}{c|}{Tgt. Acc.} & \multicolumn{2}{c|}{PL Acc.} & \multicolumn{2}{c|}{Tgt. Acc.} & \multicolumn{2}{c|}{PL Acc.}  \\
\cline{2-9}
 & Proca & Ours & Proca & Ours & Proca & Ours & Proca & Ours \\
\hline
0 (0-9) &43.7 & \textbf{44.7} & 42.3 & \textbf{48.4} & \textbf{42.2} & 35.3 & \textbf{51.0} & 47.7 \\
1 (10-19)& \textbf{68.2} & 55.4 & 61.1 & \textbf{69.6} & 57.9 & \textbf{64.2} & 55.2 & \textbf{64.2} \\
2 (20-29)& \textbf{43.0} & 31.6 & 36.8 & \textbf{40.1} & \textbf{57.7} & 55.3 & 41.9 & \textbf{49.6} \\
3 (30-39)& \textbf{60.3} & 54.8 & 55.6 & \textbf{57.2} & \textbf{53.3} & 51.0 & \textbf{53.3} & 52.6 \\
4 (40-49)& \textbf{60.7} & 56.4 & 59.1 & \textbf{62.4} & \textbf{42.0} & 41.9 & 57.7 & \textbf{59.0} \\
5 (50-59)& \textbf{54.8} & 52.4 & \textbf{52.1} & 47.4 & 55.2 & \textbf{67.7} & 57.8 & \textbf{58.5} \\
6 (60-65)& \textbf{54.6} & 45.1 & \textbf{54.2} & 51.8 & \textbf{51.0} & 42.4 & \textbf{41.6} & 35.2 \\
\hline
\end{tabular}%
}
\caption{Training step-wise accuracy comparison with different sequence: `Tgt. Acc.' denotes classification accuracy of target model and `PL Acc.' denotes pseudo-labeling accuracy.}
\label{table:comparison}
\end{table}

The table \ref{table:comparison} presents the step-wise accuracy comparison of our method, ProCA, and the baseline model. Each step increases the number of learned classes by 10. Sequential (Seq) and reverse (Rev) orders of incremental training are compared to evaluate how the order of class presentation affects performance. In the sequential order, our method consistently achieves higher accuracy in most steps, notably surpassing ProCA in the 10-19 and 20-29 intervals with accuracies of 69.6\% and 40.1\%, respectively. This indicates that our CPL-GMM method can particularly  alleviate the catastrophic forgettig effectively, learning new classes simultaneously.  However, in the reverse order, ProCA shows better stability across steps, although our method still performs competitively. These results suggest that while our clustering-based pseudo-labeling method can achieve high initial accuracy, further refinement is necessary to maintain performance across more challenging incremental learning scenarios.

\begin{figure}[htb!]
  \centering
  \begin{subfigure}[c]{0.45\textwidth}
    \centering
    \includegraphics[width=\textwidth]{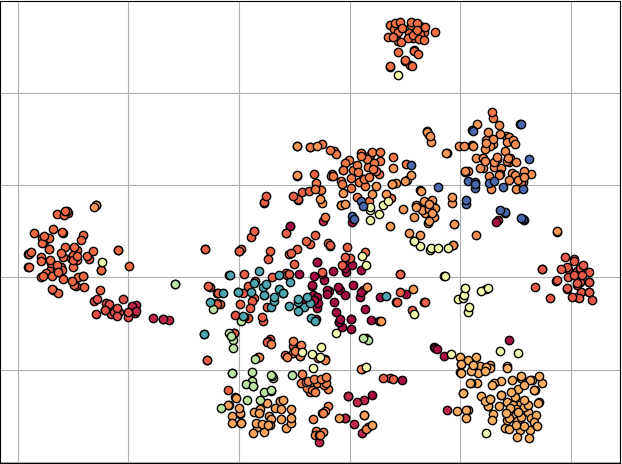}
    \caption{points of features by classes and each features matching}
    \label{fig:first}
  \end{subfigure}
  \hfill
  \begin{subfigure}[d]{0.45\textwidth}
    \centering
    \includegraphics[width=\textwidth]{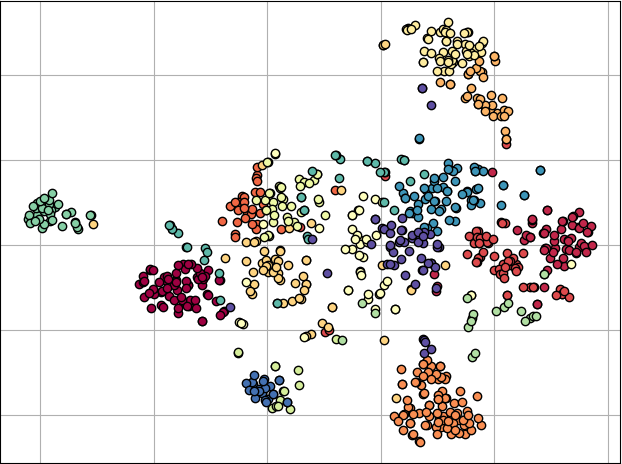}
    \caption{points of features by classes and cluster matching}
    \label{fig:second}
  \end{subfigure}
  \caption{A t-SNE visualization of pseudo-labeling in 10-19 scope.}
    \label{fig:tsne}
\end{figure}
% figure 4

Furthermore, a t-SNE visualization comparing traditional sample feature mean-based pseudo-labeling and GMM clustering-based labeling as shown as Figure \ref{fig:tsne} confirmed that our clustering method is well-executed. This figure represents data in class range 10-19, that each points are one feature value by one sample and they are colored as pseudo-labeled classes. As this figure implies that our approach can have benefits, the label matching rate in the 10-19 range was higher, as observed in Table \ref{table:comparison}. This suggests that our method could achieve better pseudo-labeling than traditional methods. 
%More detailed visualizations of these results can be found in the appendix. 
However, it is important to note that while the pseudo-labeling accuracy was higher, the target accuracy did not always correspond proportionally. This discrepancy suggests that high pseudo-labeling accuracy does not always translate directly to higher target accuracy, indicating that other factors may influence the final model performance.

%Furthermore, a t-SNE visualization comparing traditional sample feature mean-based pseudo-labeling and GMM clustering-based labeling \ref{fig:second} confirmed that our clustering method is well-executed. Specifically, the label matching rate in the 10-19 range was higher, as observed by \ref{table:comparison}. (In each training step, the number of learned classes is increased by 10, and pseudo-labeling is performed on the newly introduced target domain data.) This suggests that with proper application, our method could achieve higher pseudo-labeling accuracy than traditional methods. More detailed visualizations of these results can be found in the appendix.

\section{conclusion}
% CIUDA의 필요성 다시 간략히 설명-->완료 
% CIUDA에서 수도레이블의 정확도가 중요하다는 점과 그 이유 설명
% 우리의 개선안의 의의 설명
% (새로 추가) 우리 개선안의 한계점
% 가능한 future work 언급

This paper presents a novel pseudo-labeling approach, which utilizes clustering algorithm, to effectively learn from the unlabeled target domain within the Class-Incremental Unsupervised Domain Adaptation (CI-UDA) framework.  
The initialization with pseudo-labeling significantly impacts the performance of the training and remembering process. Thus, the accuracy of pseudo labeling would be highly important. Our novel GMM clustering based pseudo-labeling(CPL)  is evaluated on the Office-Home-CI dataset across various domain transition scenarios. As a result, our model demonstrate its efficacy in enhancing the partial training mean accuracy within the CI-UDA context. From these results, we show potential of our approach that utilizes both information of source domain and distribution of target data.
We anticipate that future studies are able to try to utilize both information more organizationally. In addition, performance is need to evaluated on diverse datasets such as OH-Home and Imagenet-Caltech-CI. We also expect that training stability also should be considered such as how stable accuracy regardless of training class order or the number of increased classes as we operate in this work. % 이 부분은 실험결과 보고 다시 수정 예정

\section{Acknowledgement}
This work was supported by Institute of Information \& communications Technology Planning \& Evaluation (IITP) grant funded by the Korea government(MSIT) (No.RS-2022-00155911, Artificial Intelligence Convergence Innovation Human Resources Development (Kyung Hee University))

	% (duplicate GMM / pseudo-labeling block removed; see Section 4)
\bibliography{references}

\newpage

\newpage

%초안 
\onecolumn

% (separate title page removed)
	\begin{center}
		\section*{Summary of this paper}	
		\setcounter{subsection}{0}  
	\end{center}

\noindent\fbox{
    \parbox{\textwidth}{
    	\begin{quote}
              \begin{center}
            \includegraphics[width=0.8\textwidth]{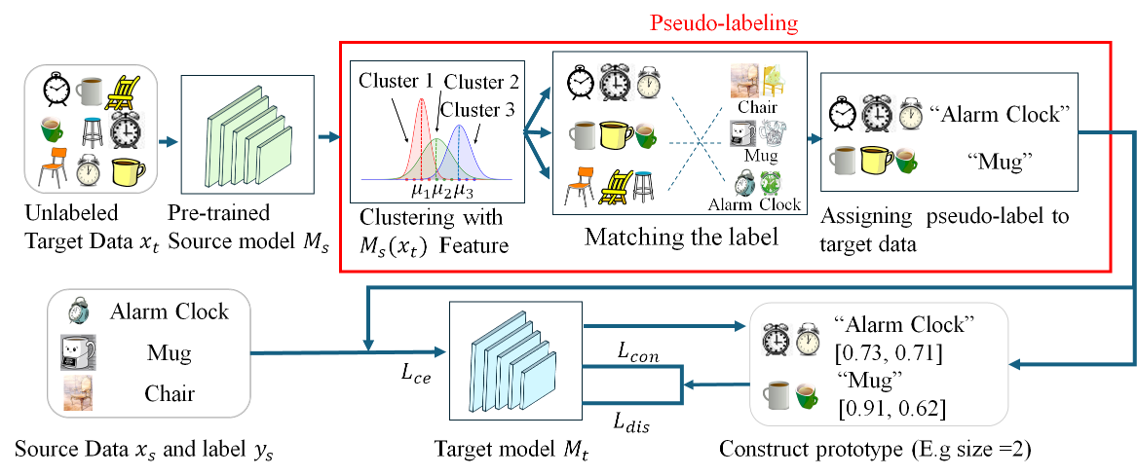}
        \end{center}
		\subsection{Problem Setup}
  The challenge lies in adapting models to unlabeled target domains where classes increase over time, which can lead to catastrophic forgetting of previously learned classes. A pre-trained source model and unlabeled target dataset are given. The main focus of this paper is to improve the pseudo-labeling accuracy for Class-Incremental Unsupervised Domain Adaptation (CI-UDA). 
		\vspace{0.5\baselineskip}
		\subsection{Novelty}
  This paper introduces a novel pseudo-labeling approach that employs clustering algorithm. Through this idea, we are able to utilize distribution of target samples as a clue not only source domain knowledge. In addition, we implement a method named CPL-GMM, which is implemented with Gaussian Mixture Model (GMM) clustering.
		\vspace{0.5\baselineskip}

		\subsection{Algorithms}
We initialize the mean of a Gaussian with the centroid from source model information, and re-allocate the class label at the end of clustering by distance between centroid and the clusters. The cluster means are calculated using GMM, and these clusters are then matched to the nearest class mean feature centroids to assign pseudo-labels.
		\vspace{0.5\baselineskip}
  
		\subsection{Experiments}
  Our method CPL-GMM, demonstrates partially higher label accuracy compared to existing methods and confirms improvements in total mean accuracy. The method is evaluated using the Office-Home-CI dataset, comprising 65 classes across four domains: Art (Ar), ClipArt (Cl), Product (Pr), and Real-World (Rw). The experiments showed that our model achieves a final accuracy of 54.3\%, compared to ProCA's 51.9\%. Various prototype sizes and assessments of training across different class areas were tested, and the results demonstrated the efficacy of our approach across multiple domain transition scenarios.
		\vspace{0.5\baselineskip}

		\end{quote}
    }
}

\thispagestyle{empty}
\end{document}